%% file: main.tex
\pdfoutput=1
\documentclass[11pt]{article}
\usepackage[letterpaper,margin=1in]{geometry}
\usepackage{amsmath}
\usepackage[T1]{fontenc}
\usepackage[utf8]{inputenc}
\usepackage{newtxtext,newtxmath}
\usepackage[scaled=0.92]{helvet}
\usepackage{microtype}
\usepackage{url}
\usepackage{graphicx}
\usepackage{booktabs}
\usepackage{array}

\usepackage{placeins}
\usepackage{etoolbox}
\usepackage{xcolor}
\definecolor{linkblue}{HTML}{1F4E9A}
\usepackage[numbers,sort&compress,super]{natbib}

\usepackage{caption}
\usepackage{setspace}
\AtBeginEnvironment{thebibliography}{\setstretch{1.0}}
\newcommand{\widefig}[1]{\makebox[\textwidth][c]{\includegraphics[width=180mm]{#1}}}
\newenvironment{widefigure}[1][tbp]{%
  \begin{figure}[#1]\noindent\hspace*{-7.45mm}\begin{minipage}{180mm}%
}{\end{minipage}\hspace*{-7.45mm}\par\end{figure}}
\graphicspath{{figures/}}
\usepackage[colorlinks=true,linkcolor=linkblue,citecolor=linkblue,urlcolor=linkblue]{hyperref}

\input{title.tex}
\author{Samrendra Roy\textsuperscript{1}, Yoon Pyo Lee\textsuperscript{1}, Kazuma Kobayashi\textsuperscript{1},\\
Souvik Chakraborty\textsuperscript{2,3}, Syed Bahauddin Alam\textsuperscript{1,4,$\ast$}\\[6pt]
\normalsize \textsuperscript{1}Department of Nuclear, Plasma, and Radiological Engineering,\\
\normalsize University of Illinois Urbana-Champaign, Urbana, IL 61801, USA\\
\normalsize \textsuperscript{2}Department of Applied Mechanics, Indian Institute of Technology Delhi, New Delhi 110016, India\\
\normalsize \textsuperscript{3}Yardi School of Artificial Intelligence, Indian Institute of Technology Delhi,\\
\normalsize New Delhi 110016, India\\
\normalsize \textsuperscript{4}National Center for Supercomputing Applications,\\
\normalsize University of Illinois Urbana-Champaign, Urbana, IL 61801, USA\\[3pt]
\normalsize \textsuperscript{$\ast$}Corresponding author: \href{mailto:alams@illinois.edu}{alams@illinois.edu}}
\date{}

\begin{document}
\maketitle

\input{body.tex}

\input{backmatter.tex}

\bibliographystyle{unsrtnat}
\bibliography{refs}

\clearpage
\input{supplement.tex}

\end{document}

%% file: title.tex
\title{\Large\bfseries Valid only where tested: language-model agents revising a pumped-loop digital twin for energy systems}

%% file: body.tex
\begin{abstract}
\noindent Digital twins of energy systems, from reactor coolant loops to cooling-water, pumped-storage and
district-heating networks, drift as geometry, valves and hardware change. We demonstrate TWINE (Twin With INdependent
Evidence), a human-supervised workflow in which language-model agents connect measurement, simulation, gated physical
experiments and model revision while people keep approval of every physical action. On an
instrumented two-tank pumped water loop, hand-held RGB-D (colour and depth) video exposed a 0.11-metre elevation error in
the deployed twin. Eight agent-designed experiments revealed missing outlet-submergence and siphon-return physics; the
revised model predicted seven sealed runs with root-mean-square level errors of 1.1--5.8 percentage points, with
pump-stop errors 2.1--3.9 times lower than parameter refitting alone, and isolated sessions given no project notes
inferred the same return path. Pre-registered transfer and tip-correction tests failed. After a bypass was installed,
nine isolated sessions from three model families diagnosed it blind; the seven completed repairs cut withheld
bypass-open error from 4.05 to 1.00--3.71 centimetres but mostly worsened bypass-shut prediction. The loop is isothermal
and unpressurised, so the energy contribution is the workflow, not plant validation: agents carried physical
discrepancies to independently scored revisions, each valid only for the conditions tested.
\end{abstract}

\section{Introduction}

Digital twins of energy infrastructure, from nuclear reactor coolant loops and research-reactor pools to pumped-hydro storage, power-plant cooling-water systems and district heating, remain useful only while their geometry, boundary conditions and physical mechanisms match the facility as built\cite{rasheed2020digitaltwin,roy2024xrdigitaltwins}. Maintaining that correspondence is an ongoing experimental task. Valves move, pumps and other hardware are replaced, sensors are recalibrated and operating procedures shift. In pumped loops, where pump coast-down and siphon breaking are safety-relevant transients\cite{seo2012siphon,kang2013siphon,nrc2007srp1531,todreas2021nuclearsystems2}, a drifted model can keep producing plausible trajectories while fitted parameters absorb unmodelled changes elsewhere. The operational question is therefore not simply how to build a twin, but how physical evidence should govern its continued use and revision.

Neural-operator digital twins, foundation models and virtual sensing extend what sparse measurements reveal about nuclear and energy systems\cite{kobayashi2024deeponetdt,hossain2025virtualsensingdt,kobayashi2026virtualsensing,roy2025foundation,roy2026foundationenergyradiation}, and agentic physical AI is being explored for energy-system operation and reactor control\cite{lee2026agenticphysicalai,lee2026multidomainagent,lee2026electricityagents}. Yet physics-based models and learned surrogates alike\cite{karniadakis2021piml,li2021fno,lu2021deeponet,kovachki2023neuraloperator} inherit errors in the geometry, mechanisms and operating conditions behind their equations or training data. Reliability studies show that average accuracy on sampled inputs cannot establish validity under sparse sensor faults, adversarial inputs or unseen regimes\cite{roy2026wavefno,roy2026sparsesensorfaults,roy2026adversarialneuraloperator}. Physical assessment must therefore specify which measurements and operating regimes support a twin's claims before those claims guide revision or operation.

Language-model agents offer a way to connect tasks that normally require separate software and expertise. Agents can generate parametric geometry\cite{hu2024scenecraft,lu2025ll3m}, recover computer-aided design (CAD) programs from point clouds\cite{rukhovich2025cadrecode}, prepare OpenFOAM simulations\cite{chen2024metaopenfoam,yue2025foamagent,fan2025chatcfd} and operate experimental tools. Self-driving laboratories have demonstrated automated chemical synthesis and experiment execution\cite{abolhasani2023sdl,boiko2023coscientist,bran2024chemcrow}, while the Virtual Lab linked agent discussion to experimentally evaluated nanobody designs\cite{swanson2025virtuallab}. AILA connected agents to an atomic force microscope and documented both task performance and failures relevant to hardware safety\cite{mandal2025aila}. These developments motivate testing whether agents can maintain the correspondence between an energy-system model and changing hardware.

That task requires more than tool execution. Geometry measurements, level and flow telemetry, acoustic recordings, commands and simulated fields have different reference frames, sampling rates and uncertainties. They must be aligned before a discrepancy has a physical interpretation. A falling level may indicate an open drain, a return path, an incorrect sensor scale or an erroneous initial state. System identification supplies methods for estimating parameters\cite{ljung1999sysid}, and equation discovery can infer dynamical relationships from data\cite{brunton2016sindy,roy2026qsindy}. Here the central problem is selecting experiments that distinguish known physical mechanisms and deciding when the model's structure must change. Approval to perform those experiments must remain separate from evidence that their resulting model is valid.

We evaluate this process on an instrumented two-tank pumped water loop that shares the pump, valve and siphon mechanisms of energy-system coolant circuits, though not their temperatures or pressures. TWINE, Twin With INdependent Evidence, names the workflow: measure the system, build its twin, freeze a prediction, test it and revise in response to the discrepancy. General-purpose language-model agents select tools, experiments and revisions. People supply physical measurements, manipulate hardware and retain approval over compute use, deployment and rig arming. Commands pass through software and firmware gates before reaching the apparatus. This arrangement makes the agents' work reviewable without treating their own judgement as either operational authority or independent validation.

The study follows the rig through measured geometry correction, an experimental identification campaign, prospective tests, a hardware modification and sensor recalibration. Its strongest test of structural revision compares models trained on the same campaign data and scored on sealed runs, and isolated sessions without the project notes test whether the diagnosis depended on prior knowledge. A separate hardware-change study gives isolated sessions an unknown modification with a documented physical answer. A calibration-design benchmark compares language-model choices with standard methods under common fitting and safety rules. These evaluations distinguish the agents' ability to integrate tools and diagnose mechanisms from their ability to select calibration experiments or produce a model that remains accurate across conditions.

The resulting record connects measurements to explicit prediction tests. It includes the video behind geometric dimensions, command histories behind dynamic responses, frozen predictions behind prospective scores and withheld runs behind hardware-change repairs. The focus is the scope of that evidence: which parts of the twin can be corrected by measurement, which mechanisms the experiments require, and which claims a given acceptance rule can support.

\section{Results}

\subsection{Agents execute the workflow while people retain operational authority}

The rig consists of open-top drums supplied from a floor reservoir by a pump, header and motorised feed valves. A common line connects the tanks, and a separate valve introduces a leak. Level tapes measure both tanks; turbine meters report total flow and tank-1 branch flow. The interface logs commanded valve states, so valve motion must be inferred from the response rather than read directly from position telemetry. Operators and agents share a web dashboard and the services beneath it (Supplementary Fig.~\ref{fig:S1}).

TWINE connects these services to measurement, modelling and simulation tools (Fig.~\ref{fig:framework}). The agents used Python, RTAB-Map, Blender and OpenFOAM alongside the rig's Hypertext Transfer Protocol (HTTP) and Model Context Protocol (MCP) interfaces. Work was distributed across sessions responsible for laboratory measurement and operation, geometry and simulation preparation, and high-performance computing (HPC). Files and messages transferred evidence between those tasks. A proposed geometry change could therefore propagate into the rendered twin and fluid domain, while an experiment could supply boundary conditions for both the reduced model and computational fluid dynamics (CFD).

People retained the decisions that authorise consequential actions (Table~\ref{tab:authority}). The operator approved rig arming, twin deployment and compute budgets. On-site work included holding the depth camera, measuring dimensions, setting hand valves, maintaining reservoir water and installing hardware. People also gave methodological direction: to verify object detections with depth, to pool valve-timing events across the logs and to use earlier contact-acoustic recordings for valve timing; a researcher identified outdated geometry in the first CFD cases. Within these boundaries, agents selected, sequenced, executed and logged all 25 campaign and prospective-validation runs. The demonstrated autonomy therefore includes experimental execution and analysis under supervision, with physical intervention and approval explicitly assigned.

\begin{widefigure}[tbp]
\centering
\widefig{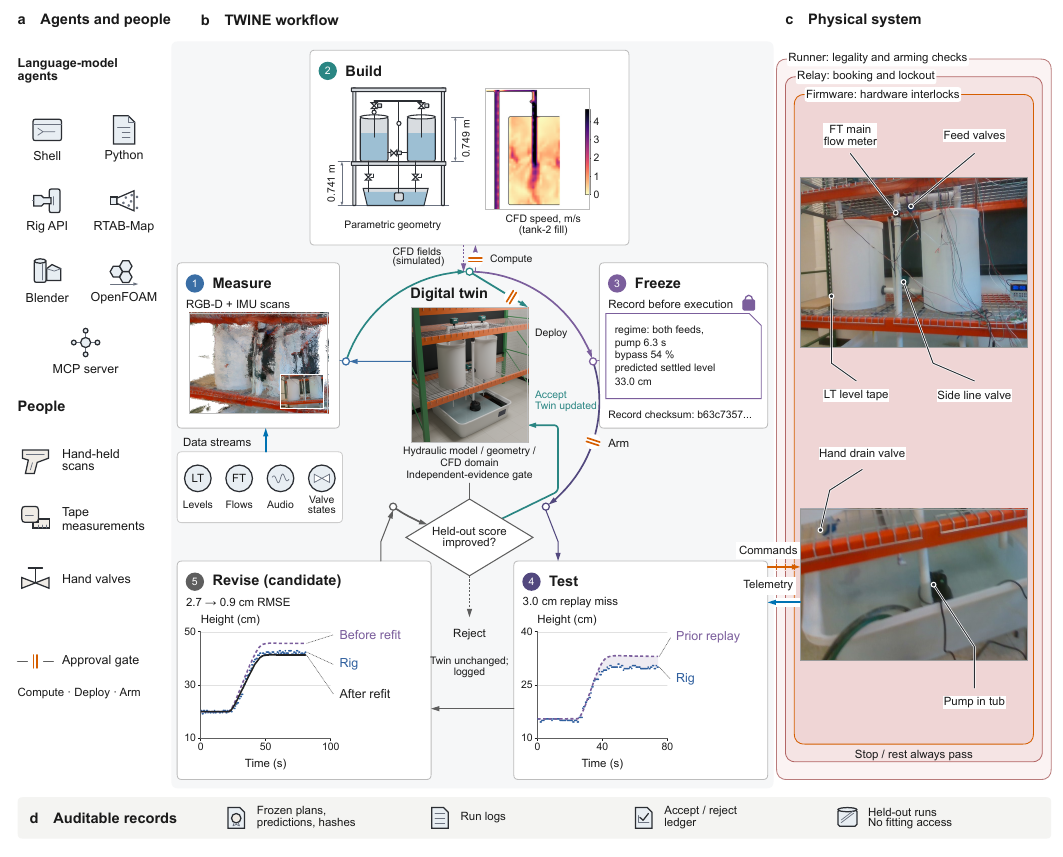}
\caption{\textbf{The TWINE workflow separates evidence from authority.}
\textbf{a}, Agents select tools; people perform physical tasks and approve compute, deployment and arming.
\textbf{b}, Measure, build, freeze, test and revise around the twin. The Test example is a retrospective replay of a held-out fill on the recalibrated rig, using pre-run parameters and recorded commands, with a 3.0\,cm final miss; it is not the stored prospective trajectory. The Revise example is the reduced model's own reference bypass law (not an agent's law) fitted on ten after-change runs, lowering one withheld bypass-open fill's root-mean-square error from 2.7 to 0.9\,cm; it failed the bypass-shut fill. The examples belong to different cycles; the recalibrated example has a pre-run timestamp rather than a logged pre-run hash.
\textbf{c}, Rig photographs and the runner, relay and firmware command path; telemetry returns directly, and stop and rest commands remain available.
\textbf{d}, Records retained for audit.}
\label{fig:framework}
\end{widefigure}

\begin{table}[t]
\centering
\caption{\textbf{Human authority and agent responsibility.} Approval permits an action; prediction tests assess its resulting model.}
\label{tab:authority}
\small
\begin{tabular}{@{}p{0.20\textwidth}p{0.36\textwidth}p{0.37\textwidth}@{}}
\toprule
Responsibility & Agent work & Human role or evidence boundary \\
\midrule
Measurement & Plan capture and process depth, acoustic and process data & Hold camera, measure dimensions, set hand valves and change hardware \\
Experiments & Design, execute and log 25 campaign and prospective-validation runs & Approve booking and arming; provide methodological direction and transfer-test safety constraint \\
Models and simulation & Rebuild geometry, identify dynamics and run CFD & Approve deployment and compute; flag outdated geometry and measure feed tips \\
Prior knowledge & Test the omitted return-flow mechanism & Project notes already described return flow through the feed (siphon-back) \\
Actuation & Issue 35 campaign valve and pump commands: 32 planned steps and 3 level-guard stops & Runner, relay and firmware gates; no firmware trip in the campaign; this audit does not validate arbitrary plans \\
Acceptance & Compare predictions with sealed or withheld measurements & Report the frozen decision rule and failures; inspect other observables and conditions before extending a validity claim \\
\bottomrule
\end{tabular}
\end{table}

Safety mechanisms operate below the agent (Supplementary Fig.~\ref{fig:S2}). The runner enforces authentication, expiring arming, rate limits and model-based legality checks. The relay enforces reservations and maintenance lockout. Firmware requires an open feed path for pump operation and stops the pump above 90\% level, upon a fed-tank sensor fault or after 180\,s. The rest state leaves both feeds open. Stop and rest requests remain available independently of the permission to initiate an experiment.

The campaign audit matched every valve and pump command to its origin: 32 were planned steps and 3 were stops triggered by the agent's level guard. All 55 mutating requests were accepted, every run ended at rest and no firmware interlock tripped. Earlier audit records contained 3,064 requests to command endpoints, including 868 refusals or overrides, mostly from security tests. These records establish command traceability during cooperative operation. They do not establish the safety of arbitrary agent-authored plans or containment of an adversarial agent with shell access. The operational contribution is an inspectable chain from an approved session to each physical command.

\subsection{Measured geometry raises the deployed twin by 0.11\,m}

The operator followed an agent-authored capture plan to record the whole rig and individual components with a hand-held RGB-D camera. The ten recordings contained 43,108 aligned colour-depth frames. Offline RTAB-Map reconstruction recovered tracking after live reconstruction repeatedly failed. The agent then combined open-vocabulary image masks with depth-based geometric checks, using Grounding DINO and the Segment Anything Model (SAM) to locate candidate objects\cite{liu2024groundingdino,ravi2024sam2}. Labels were accepted only when the corresponding depth had an appropriate shape, size and position.

The decisive height measurements came from individual frames rather than the assembled map (Supplementary Fig.~\ref{fig:S3}). Whenever the floor was visible, the agent fitted a floor plane within that frame and measured the object relative to it. This avoided dependence on registration between views. The first beam's top was measured at 0.736\,m using colour masks and 0.746\,m using segmentation masks, whereas the deployed twin placed the beam at 0.53--0.63\,m (top 0.627\,m). An independent measurement of the top beam from the fused cloud likewise placed it about 0.11\,m above the deployed twin. Agreement across these measurements supported an elevation correction.

The distinction between local measurement and map appearance mattered. Fused surfaces could have small local residuals while corresponding object surfaces remained displaced between views. Object bundle adjustment, which jointly fits one cylinder and small per-frame pose corrections, raised the inlier fraction of a drum cylinder fit from 0.27 to 0.38--0.39 in every rerun, yet the fitted diameter ranged from 465 to 508\,mm across reruns. The fused point sets consequently served as geometric cross-checks rather than the source of final dimensions. The more distant middle-beam measurement was also flagged rather than applied because it rested on limited observations and disagreed with a taped shelf gap. The correction used the well-supported first-beam elevation while retaining measured shelf separations.

Close-range dimensions supplied independent checks (medians across frames; $\pm$ is the standard error): drum diameters were 472.7$\pm$3.3\,mm for tank~1 and 480.6$\pm$4.0\,mm for tank~2 against a 470\,mm tape measurement, drum height was 0.732\,m against 0.749\,m, and the riser's outside diameter was 48.0\,mm against the 48.3\,mm catalogue value, discrepancies of 0.6--2.3\%. These checks support the selected depth measurements, although the camera's $\pm$2\% scale specification is not an uncertainty for every fitted dimension. Features requiring distant or poorly constrained views, including the drum gap, retained tape values. Measurement selection was therefore based on the evidence for each dimension rather than a general preference for scanning over manual measurement.

The Blender script stored dimensions in a common parameter table, so changing the first-beam height propagated through dependent geometry (Fig.~\ref{fig:twin}). Replacing the derived 0.627\,m height with 0.741\,m raised the header axis from 1.636 to 1.750\,m and placed the top beam consistently with its independent scan. The same build exported a closed CFD domain containing 253.8\,L with eight boundary patches and zero non-manifold edges. With operator approval, the corrected twin, subsequently updated with directly measured feed tips, replaced the deployed live view.

A coherent rendering had concealed an error in the rig's elevation. The correction is reproducible through the shared parameter table, but its physical basis is the floor-referenced measurements and the retained tape references; the rendered geometry and simulation domain are outputs of that evidence, not further measurements confirming it.

\begin{widefigure}[tbp]
\centering
\widefig{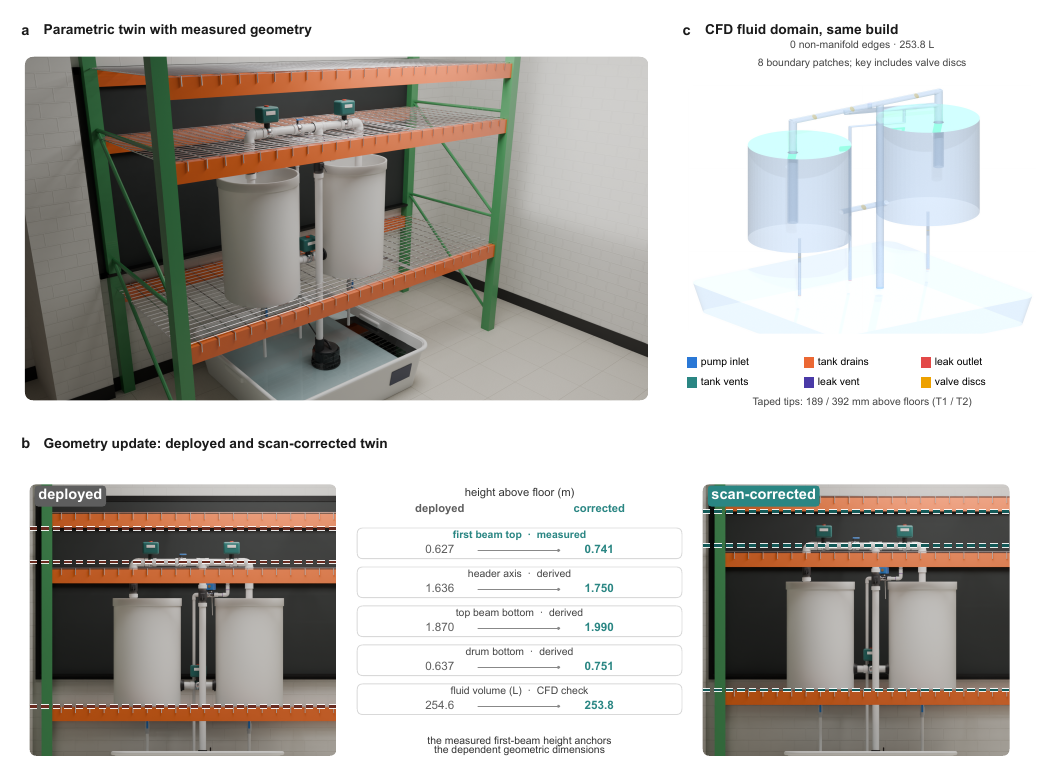}
\caption{\textbf{Measurements correct the parametric twin.}
\textbf{a}, Rendered scan-corrected geometry.
\textbf{b}, Deployed and corrected front views. The first-beam top changes from 0.627\,m (deployed) to 0.741\,m (measured); dependent header, top-beam and drum elevations follow. Fluid volume changes from 254.6 to 253.8\,L.
\textbf{c}, Exported CFD domain with eight boundary patches; the colour key distinguishes open-boundary groups and valve discs. Rendered feed tips use the taped heights (tank~1, 189\,mm; tank~2, 392\,mm), not the later measured 127 and 279\,mm.}
\label{fig:twin}
\end{widefigure}

\subsection{Physical experiments require outlet-submergence and return-flow terms}

Geometry alone could not resolve the dynamic discrepancy. An initial lumped model calibrated on archived runs produced a held-out median level error of 12.6 points (percentage points of the level tape), compared with the rig's 1.05-point repeatability. Its adjustable supply head could absorb the elevation correction, making dynamic agreement unable to distinguish the deployed and corrected geometry. Unknown hand-valve settings, actuator delays and flow-meter scales provided further opportunities for parameter compensation. New experiments were required to separate these effects.

The agent executed eight experiments in 30\,min, each from a recorded plan with telemetry, video and stopping guards (Supplementary Table~\ref{tab:S1}; Fig.~\ref{fig:loop}). They covered pump startup, single-feed filling, isolated drainage, a familiar valve configuration, discriminating valve closures and frozen predictions. The campaign first exposed a configuration change: the fitted effective drain openings of tanks~1 and~2 were 51\% and 63\% below their archived values. The operator subsequently confirmed partially closing the tank-2 hand drain without updating its declaration; the tank-1 change remained unexplained. The estimate for the untouched common line also shifted (+14\%), indicating that fitted hydraulic parameters can absorb unmodelled effects and should prompt inspection rather than stand alone as fault attribution.

Actuator timing affected both prediction and experiment planning. While the tank-2 feed valve was opening, tank~1 kept filling from 37 to 73\% before the valve completed its travel, triggering the agent's level guard. The observation established the need to reserve headroom for continued filling during valve motion. Pooling logged commands issued under flow yielded an opening dead time of 2.66\,s followed by a 7.31\,s ramp for the tank-2 feed, and a closing dead time of 2.40\,s for the tank-1 feed whose ramp was not identifiable; the other two feed-valve directions remained untimed. Contact-acoustic recordings supplied complementary timing bounds without measuring valve position directly, and the first experiment's 5-s pump pulse constrained pump startup and coast-down. These quantities converted nominal command histories into more realistic hydraulic boundary conditions.

A valve-closing experiment then contradicted the model's assumed response. When the tank-1 feed was commanded shut as its outlet became submerged, branch flow rose from 76 to 110\,L\,min$^{-1}$ over the first 3\,s before falling. The agent considered an actuator-alignment explanation and an outlet-submergence explanation: completing the water column in the feed drop could add driving head while the valve was moving. It selected the next experiment to distinguish them, repeating the closure with the outlet already submerged. Flow then decreased monotonically. This supported including the full drop head only when the outlet was submerged. The comparison contained one event per condition, and the level guard ended the second response after 4.5\,s, so it established a useful structural distinction without fully characterising valve closure.

The next frozen prediction (blind prediction A), with both feeds open, captured the broad level response but exposed inconsistency between branch-meter flow and tank-volume balance. Fitting a scale factor per meter accounted for part of that discrepancy, although independent volumetric calibration is needed to separate meter bias from residual model error. The final campaign prediction (blind prediction B) was more decisive: after pump stop with only the tank-1 feed open, the model predicted 24\% level after 30\,s, while the rig reached 7\%. Flow indications continued for about 25\,s despite the stopped pump. The meters report magnitude, so continued readings were consistent with water returning through the feed, header, riser and stopped pump.

The campaign model omitted this return path even though project notes already described siphon-back on the rig. The experiment therefore tested whether an established mechanism belonged in the model, rather than discovering new physics. The agent added a return-flow term active when the pump was off, the riser remained wet and the feed configuration supported the siphon, terminating when the level exposed the tank-1 feed tip. The failure provided direct evidence against omitting the return path; the revised equations then made a new, testable prediction.

\begin{widefigure}[tbp]
\centering
\widefig{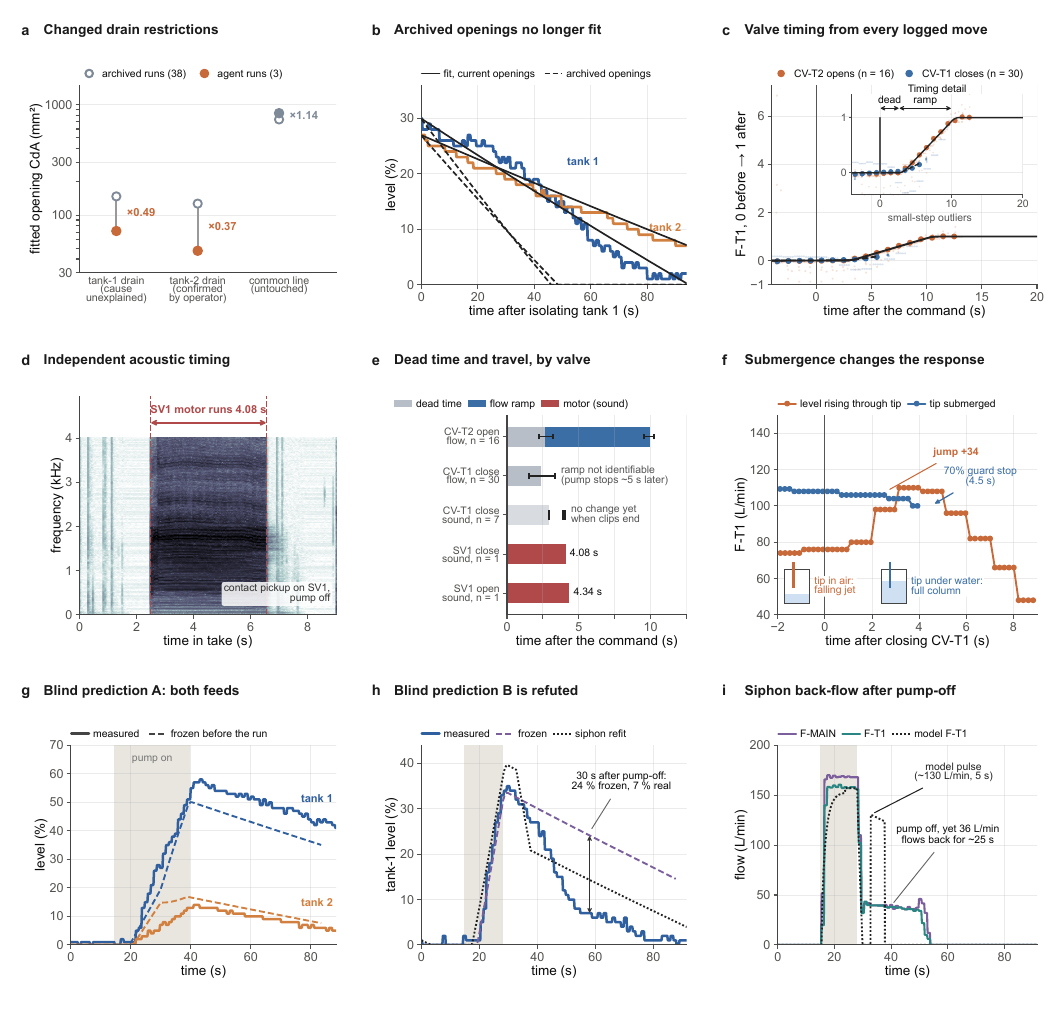}
\caption{\textbf{Experiments identify configuration changes and missing physics.}
\textbf{a}, Effective drain openings fitted to archived and campaign runs; bars show standard deviations.
\textbf{b}, Archived openings fail the isolated-drain experiment.
\textbf{c}, Pooled normalised tank-1 branch-flow responses to tank-2 feed openings ($n=16$) and tank-1 feed closings ($n=30$), with interquartile bands and fitted meter-window-averaged timing.
\textbf{d}, Contact-acoustic spectrogram of a pump-off leak-valve closure.
\textbf{e}, Timing estimates with 95\% bootstrap intervals and acoustic bounds.
\textbf{f}, Closing responses as the feed tip becomes submerged and when already submerged.
\textbf{g}, Frozen both-feed prediction.
\textbf{h}, Refuted pump-stop prediction and an in-sample refit with return flow.
\textbf{i}, Persistent metered flow magnitude after pump stop. Shading indicates pump operation; predictions are aligned at pump start or stop. CV-T1 and CV-T2, tank-1 and tank-2 feed valves; SV1, leak valve; F-MAIN and F-T1, total and tank-1 branch meters. Blind predictions A and B are the frozen both-feed and pump-stop predictions (experiments 7 and 8 in Supplementary Table~\ref{tab:S1}).}
\label{fig:loop}
\end{widefigure}

Seven sealed runs tested the frozen campaign model: repeated tank-2 fills and pump stops, including higher initial levels. Predictions and plans were recorded before execution, and the measurements were excluded from fitting. Root-mean-square (r.m.s.) level errors were 1.1--2.5 points for the fills and 5.3--5.8 points for the pump stops. The fill results approached the variability between repeated runs, whereas the similar pump-stop errors across repeats and starting levels indicated a systematic discrepancy. All sealed runs completed without an abort, guard stop or firmware trip.

A sensitivity analysis of the lumped model (Fig.~\ref{fig:validation}a) explains why hand-valve settings and similar quantities had to be identified from experiments rather than scanned. It ranked the effective drain and siphon restriction first (28\% change in drain time and siphon flow for $\pm$1\,mm of effective bore), then the reservoir water level (10\%), the first-beam height (10\%) and the drum diameter (9--10\%); the two dominant inputs, the hand-valve restriction and the reservoir water level, cannot be scanned and must enter the model as calibrated quantities.

A same-data comparison isolated the contribution of structural revision (Fig.~\ref{fig:validation}d). The model frozen before adding return flow was compared with the same structure refitted to all eight campaign experiments and with the structurally revised model fitted to those experiments. Each was driven by the actual command timeline on the sealed runs. Parameter refitting alone reduced pump-stop errors by only 5--8\%; structural revision reduced them to 5.3--5.8 points, 2.1--3.9 times lower than parameter refitting alone. The strongest gains occurred at initial levels absent from the campaign. This comparison supports the return path as a necessary model component rather than attributing improvement merely to additional calibration data.

The retained flow measurement revealed what the level score concealed. The revised term produced a return pulse that was too strong and too short, increasing branch-flow error from 18.7--22.2 to 24.3--30.2\,L\,min$^{-1}$. Its fitted break height (197\,mm) agreed with the taped feed tip (189\,mm), but direct measurement later placed the tip at 127\,mm, and back-flow on the rig ended near that height (124--138\,mm). Agreement between a fitted parameter and a geometric estimate had therefore certified neither. Refitted post hoc with the measured tip, the branch-flow error fell to 11.7--13.0\,L\,min$^{-1}$, while the transient rate remained a separate physical requirement.

The campaign also supplied calibrated boundary conditions for free-surface CFD on the corrected geometry with the taped feed tips, run by an agent on the National Center for Supercomputing Applications (NCSA) Delta system (Supplementary Fig.~\ref{fig:S4}). Simulated levels were computed from the volume-integrated water fraction, rather than from local probes that respond to splash and foam, and compared with the rig's measured levels. Over the 25\,s after the pump stopped, the simulated tank-1 level drop matched the five sealed pump-stop runs within 3.1--4.6 points r.m.s., against 4.8--10.3 points for the campaign model's frozen predictions over the same window; the fill case reproduced the sealed tank-2 rise (2.36\%\,s$^{-1}$ against 2.36 and 2.42\%\,s$^{-1}$ on the rig). The leak case predicted that, at full flow, the opened leak valve passes mostly air and barely slows the tank-2 fill. A pre-registered rig test measured a rise-rate ratio of 0.97 with the leak valve open versus shut, meeting the frozen support criterion (at least 0.95; at most 0.90 would have refuted it), but its 95\% interval (0.83--1.11) includes 0.86, the ratio expected if the valve passed its flow as water. These simulations produced fields suitable for an operator-learning dataset; no learned operator was validated here.

\begin{widefigure}[tbp]
\centering
\widefig{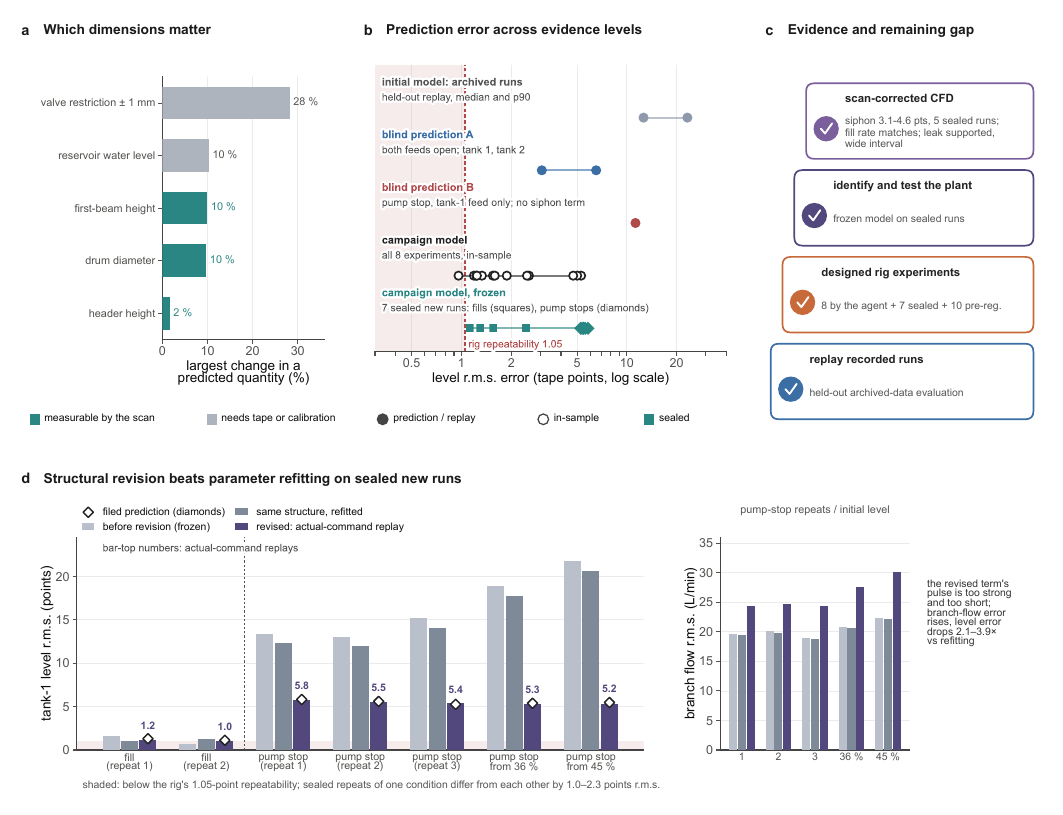}
\caption{\textbf{Sealed runs distinguish structural revision from parameter refitting.}
\textbf{a}, Sensitivity to uncertain dimensions and states; colours distinguish scan-measurable quantities from those requiring tape measurement or calibration.
\textbf{b}, Level errors across archived, campaign and sealed evaluations; filled markers denote prospective predictions or held-out replay, hollow markers in-sample fits, and shading the 1.05-point repeatability.
\textbf{c}, Validation ladder from replay through experiments, identification and calibrated CFD (taped feed tips). The leak-test rise-rate ratio has a 95\% interval of 0.83--1.11 (two runs per condition), which includes the 0.86 expected for a water leak; rebuilt with the measured tips, the CFD stops back-flow at 107\,mm against 124--138\,mm on the rig.
\textbf{d}, Sealed-run command-timeline replay (tank-1 level r.m.s.) for the unrevised, refitted and structurally revised models; diamonds show filed campaign-model predictions. Right, branch-flow r.m.s. on the pump-stop runs, where the revised term's pulse costs accuracy.}
\label{fig:validation}
\end{widefigure}

\subsection{Isolated sessions infer the return path without project notes}

Because the project notes loaded into every campaign session already described siphon-back, the revision could have been recalled rather than inferred. Fresh, isolated sessions therefore received the eight campaign runs with every descriptive label removed, the model as it stood before the failure, its frozen prediction for the pump-stop experiment and the plans of five of the sealed runs (three pump stops and two fills); seven of 13 Claude sessions also received the notes that existed before the campaign (Supplementary Table~\ref{tab:S2}). All six sessions without notes (three Claude Opus, three Claude Sonnet) identified the same mechanism: tank~1 draining back through its feed drop, the header, the riser and the stopped pump until air enters. Each cited the same two observations, the branch meter still reading after the stop and a level falling about 3.6 times faster than the drains allow, and each added a physical return-flow term. Without notes, the revised models predicted the three sealed pump stops with a mean error of 2.2 points (standard deviation 0.4 across sessions), against 5.6 for the campaign model's own revision and 15.6 for the unrevised model. The same no-notes package run in a second agent framework (two OpenAI sessions in Codex) gave the same diagnosis and pump-stop errors of 1.85 and 1.63 points; both sessions fitted the siphon break about 45\,mm below the taped feed tip, kept that conflict with the documented geometry explicit and recommended measuring the tip, the measurement that later placed it at 127\,mm. Diagnosis was at ceiling with and without notes (13 of 13 Claude sessions), so the trial does not show that the campaign agent did not recall the mechanism; it shows that the notes were not necessary to infer it from the data.

\subsection{Prospective tests and design comparisons bound the campaign gains}

The pre-registered transfer and tip-correction tests failed their stated rules. After a header-valve change, refitting the permitted branch resistance improved both tanks' predictions but missed every prescribed error bound; the scored record included an initial draining period absent from the prediction, and an untested pump-off valve configuration remained problematic. Correcting the feed tip lowered the error on every pump-stop test (2.8, 3.2 and 4.9 points, against 5.8, 5.6 and 7.5 for the campaign model), but the corrected model failed the pre-registered rule because one error exceeded 4.0 points; post hoc, the remaining error lay in the return-flow rate at higher head.

Separately, in a benchmark where language-model designers chose calibration experiments for an identified rig model under the same safety gate, fitting procedure and adoption rule as standard designs (D-optimal, prediction-oriented, an uncertainty rule and random choice), language-model selection showed no general advantage. The primary designer (Claude Haiku with the full prompt, which advised isolating the most uncertain parameter) was worse than random choice in the confirmatory simulation tests, stopping the pre-registered comparison sequence. Under a pre-registered amendment on fresh seeds, a corrected prompt that dropped the isolation advice and valued an experiment only by how much it improved the judged predictions beat random choice and was non-inferior to the uncertainty rule and prediction-oriented design in commissioning (identifying the tank-2 and common-line parameters from generic starting values), but did not establish an advantage over random choice in routine recalibration. These outcomes distinguish useful diagnosis and model revision from transferable prediction and consistently effective experiment selection.

\subsection{Blind sessions identify an installed bypass, but repair accuracy depends on regime}

The hardware-change study introduced a modification with a known physical answer. The operator installed a proportional bypass from the pump riser back to the reservoir, below the main flow meter. Its submerged return and actuated valve provided a controllable path absent from the reduced model. Isolated sessions received the pre-change model, 30 before-change runs and 21 accessible after-change runs. Four further runs were withheld. The first task disclosed only that hardware had changed; command and feedback for the new valve appeared under neutral channel names.

All nine sessions from three model families identified the change on every item of the fixed diagnosis key: its kind, location, controlling signal and direction of effect. In the first three sessions the decisive observation was a stepped test in which metered main flow fell from 174 to 73\,L\,min$^{-1}$ as the new channel opened: an outlet downstream of that meter would have left the metered flow unchanged or raised it, so the sessions placed the diverted flow below the meter, under the new signal's control. This established blind diagnosis against the documented hardware change, independently of how well a subsequent fitted model predicted levels.

In the repair stage, sessions were told what had been installed and asked to submit a bypass law and fitted model. The first sessions each proposed an orifice form,
\[
Q=c_1u^n\sqrt{H},
\]
where $u$ is valve opening and $H$ is the head at the tee. The submitted laws were evaluated inside the model's hydraulic network. Common tools provided run access, model replay and bounded least-squares fitting, while denying access to withheld measurements. The reference was the reduced model's own bypass law fitted with the same tool.

The seven completed repairs (the two OpenAI repeats stopped at their spending caps after the diagnosis) reduced mean error on the withheld bypass-open fills from 4.05 to 1.00--3.71\,cm, but six of the seven worsened the bypass-shut prediction substantially (Table~\ref{tab:hwchange}; Fig.~\ref{fig:hwchange}). The remaining repair, a Claude session, kept the shut error near its pre-change value (2.66 against 2.30\,cm) at the cost of the weakest open-fill improvement (3.71\,cm). Because the bypass term vanishes when the valve shuts, the discrepancy arose through refitted shared parameters and their interaction with the model structure. A post hoc ablation on the same withheld runs tested other refit policies: holding the shared parameters at their pre-change values restored the shut fill (2.31\,cm, against 2.30 before the change) but left the open fills at 3.44--3.45\,cm, and fitting shared parameters and law jointly on before- and after-change runs gave 1.70--2.26\,cm shut and 3.46--3.84\,cm open. No tested policy predicted both conditions as well as the repairs predicted the open one, which points to the model structure, with one set of shared parameters for both conditions, rather than to the refit procedure alone. In a pre-registered variant, one further session per model was told that both conditions would be scored, with a pass rule of at most 2.5\,cm open and 3.0\,cm shut; both completed variants failed it (Claude 3.82 and 3.29\,cm, Gemini 3.40 and 2.31\,cm), and the OpenAI variant stopped at its spending cap. The repairs were therefore useful within the open-bypass regime; they were not generally repaired models.

Diagnosis replicated more consistently than repair quality. Every session completed the diagnosis, but only one of the three OpenAI sessions completed its repair. Claude and Gemini completed all repairs, with variation both within and between families. The experiment consequently supports replicated identification of the installed mechanism, but its repair scores cannot rank models: the completed sample differs by family, and Gemini ran inside Google's Antigravity agent while Claude and OpenAI used a fixed application programming interface (API) harness.

This evaluation also differs from prospective rig operation. The isolated sessions predicted measurements that had already been recorded but were withheld from them, which lets one physical modification and one set of withheld runs test repeated sessions without repeating the installation. The prospective campaign, by contrast, froze predictions before the corresponding physical runs existed. The two forms of evidence support different claims and are reported separately.

\begin{table}[t]
\centering
\caption{\textbf{Blind hardware diagnosis and withheld prediction.} Diagnosis counts sessions matching all four key items. Errors are tank-1 level r.m.s. in centimetres, mean (range) over completed repairs; open-fill scores average two runs. The both-conditions variant required open error $\leq$2.5\,cm and shut error $\leq$3.0\,cm. OpenAI repeats and its variant stopped at spending caps. Different execution frameworks prevent a controlled model ranking. API, application programming interface.}
\label{tab:hwchange}
\small
\begin{tabular}{@{}p{0.25\textwidth}ccccc@{}}
\toprule
Model or reference & Diagnosis & Repairs & Open fills & Shut fill & Drain \\
\midrule
Claude Opus 5.5, API & 3 of 3 & 3 & 2.62 & 7.39 & 0.86 \\
 & & & (1.87--3.71) & (2.66--10.29) & (0.55--1.01) \\
OpenAI gpt-6-astra, API & 3 of 3 & 1 & 1.81 & 11.04 & 1.03 \\
Gemini 4 Neon, Antigravity & 3 of 3 & 3 & 1.12 & 7.18 & 0.83 \\
 & & & (1.00--1.26) & (6.20--7.96) & (0.76--0.90) \\
\midrule
Both required: Claude & -- & 1 & 3.82 & 3.29 & 1.35 \\
Both required: Gemini & -- & 1 & 3.40 & 2.31 & 0.96 \\
\midrule
Before change & -- & -- & 4.05 & 2.30 & 0.96 \\
Reference bypass law & -- & -- & 1.82 & 9.81 & 0.87 \\
\bottomrule
\end{tabular}
\end{table}

\begin{widefigure}[tbp]
\centering
\widefig{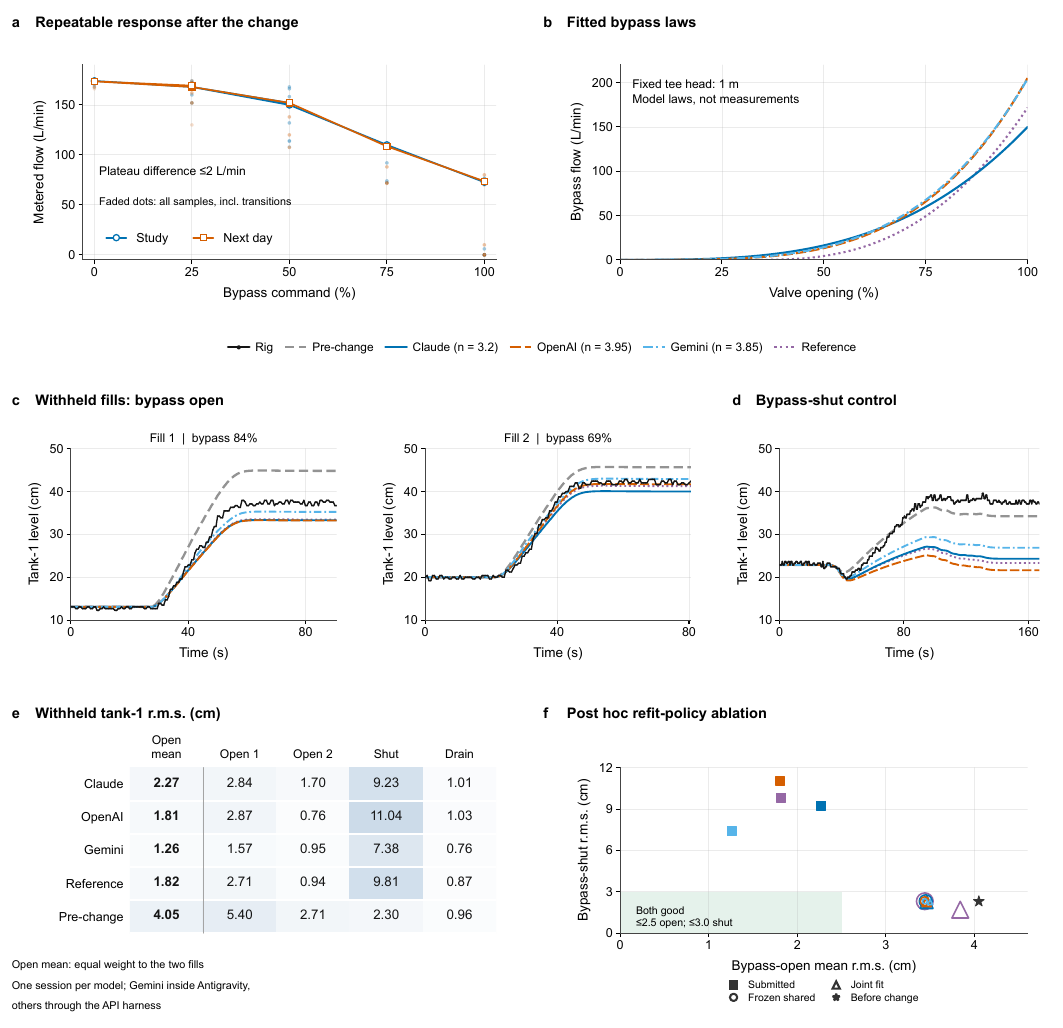}
\caption{\textbf{Hardware diagnosis and prediction after bypass installation.}
\textbf{a}, Flow versus opening in the study and subsequent repeat; faded samples include transitions, connected markers show settled medians.
\textbf{b}, Submitted and reference laws at a fixed tee head of 1\,m above the reservoir; legend exponents describe the submitted laws.
\textbf{c}, Withheld bypass-open fills.
\textbf{d}, Withheld bypass-shut fill.
\textbf{e}, Tank-1 level r.m.s. on all four withheld runs. Panels b--f use each model's first-session repair and the fitted reference (panels c--f also the pre-change model); Table~\ref{tab:hwchange} gives all sessions.
\textbf{f}, Post hoc refit-policy ablation comparing submitted models, fixed shared parameters and joint before/after fitting; star, pre-change model. Shading marks the later pre-registered both-conditions rule; nested symbols keep coincident laws visible.}
\label{fig:hwchange}
\end{widefigure}

\subsection{An improved endpoint score can coexist with a worse trajectory}

After ruler calibration of both level tapes, a further session ran a bypass sweep, which repeated the hardware-change study's step test within 2\,L\,min$^{-1}$ at every common opening (Fig.~\ref{fig:hwchange}a), and 12 agent-planned experiments, withholding a drain and a fill. The accepted refit reduced tank-1 end-level error from 4.96 to 0.95 tape points and median tank-1 trajectory error from 3.37 to 1.27, while tank-2 trajectory error increased from 1.81 to 3.04. The acceptance rule required a lower tank-1 endpoint error and no worse tank-1 trajectory (within 0.25 points); tank~2 was reported but not part of it. These held-out records selected the revision and were not a subsequent independent validation set. The result shows why acceptance criteria must span every observable whose accuracy the deployment is meant to preserve.

\section{Discussion}

TWINE demonstrates an experimentally grounded role for language-model agents in maintaining the digital twins on which energy systems increasingly depend. The agents connected sensing, geometry construction, hydraulic identification, simulation and physical operation through common records and explicit approval boundaries. Their contribution was the ability to carry a discrepancy across those interfaces and turn it into a candidate revision and a scored prediction. The evidence supporting the revision remained external to the agent's explanation: measurements, controlled changes, withheld records and predictions frozen before execution.

The geometry result illustrates why model coherence is insufficient. A dimension table can generate a consistent rendering and a watertight fluid domain while preserving an incorrect elevation. The correction became credible because measurements referenced the physical floor and independent features supported the displacement. Conversely, improving a point-cloud fitting objective did not make every fitted dimension reliable. The workflow benefited from selecting the measurement method appropriate to each quantity and retaining unresolved dimensions from independent references. This is a metrological requirement that automation does not remove.

The identification campaign shows a complementary limitation of parameter fitting. A reduced model can compensate for geometric or hydraulic errors through effective heads, resistances and sensor gains. Calibration must therefore account for model discrepancy\cite{kennedy2001calibration}. The discriminating submergence experiment and the frozen pump-stop prediction supplied evidence about missing mechanisms, and isolated sessions without the project notes reached the same return path from the data alone. Comparing revised and unrevised structures on common data then separated a structural gain from the benefit of further fitting. Retaining both level and flow observations made it possible to see compensation that a single aggregate score would have hidden.

These findings suggest a practical division of labour. General-purpose agents can integrate heterogeneous tools, organise evidence and propose mechanistic explanations. Standard identification and experimental-design methods provide established ways to fit parameters and choose measurements\cite{ljung1999sysid,huan2024oed}. Physical inspection resolves quantities that neither data fitting nor external scanning identifies reliably. Human approval determines whether the proposed action is permitted. A trustworthy workflow combines these functions and records the evidence connecting them, rather than making the agent responsible for certifying its own output.

Acceptance is itself an engineering specification. A rule determines which errors matter, which configurations must remain accurate and what data can select a revision. An endpoint criterion answers a different question from a full trajectory criterion, and evaluating a newly exercised flow path does not assess performance elsewhere in the network: after the bypass was installed, blind diagnosis replicated across three model families, but repairs fitted with the bypass in use mostly degraded the configuration with it shut. These choices should be fixed before the scored evidence is inspected. Once measurements have influenced model selection, further independent observations are required for a new validation claim.

The paired experimental and simulation record also supports a route towards physically assessed scientific machine learning. Simulated fields can provide training targets for operator surrogates and foundation models of energy systems\cite{roy2025foundation,roy2026foundationenergyradiation}, while measured levels, flows and timing provide observations against which deployed predictions can be tested. Sparse sensors constrain only part of a spatial field, however, so agreement at those sensors cannot establish pointwise field accuracy\cite{kobayashi2025proxiestofields}. Active selection of training samples\cite{roy2026activelearningneuraloperators}, efficient virtual sensing\cite{yoo2026energyefficientno} and continual updating of deployed operators\cite{roy2026opus,roy2026neuromorphic} can complement this workflow, but a surrogate would need its own prospective evaluation on the rig.

For energy systems, the contribution of TWINE is an auditable maintenance workflow rather than plant validation. Reactor coolant loops, research-reactor pools, pumped hydro and pumped storage, power-plant cooling-water systems and district heating all rely on twins that must remain valid as valves, pumps, sensors and hardware change. The apparatus exercises pumped-loop mechanisms (pump coast-down, siphon breaking, outlet submergence and bypass flow) with established counterparts in reactor and coolant-system analysis\cite{seo2012siphon,kang2013siphon,nrc2007srp1531,todreas2021nuclearsystems2}. What transfers to energy infrastructure, including emerging agentic AI for energy-system operation and reactor control\cite{lee2026agenticphysicalai,lee2026multidomainagent,lee2026electricityagents}, is how discrepancies are detected, tested and authorised: human approval kept separate from agent diagnosis, revisions scored on independent runs, and validity claims bounded to the observables and regimes tested. The rig is isothermal, operates at atmospheric pressure and has no heat transfer, boiling or similarity scaling, so its numerical errors and fitted parameters remain properties of this apparatus and its tested configurations, not benchmarks for plant or reactor behaviour.

Finally, reproducibility rests on preserved evidence rather than exact regeneration of agent behaviour. Proprietary models sample stochastically and may change or become unavailable. Plans, tool calls, submitted equations, model parameters, frozen predictions and audit logs preserve what happened and allow the reported comparisons to be checked. Human contributions and prior knowledge must be recorded alongside those artefacts. For energy-system operation, TWINE offers a workflow in which changing hardware prompts new evidence, proposed twin revisions face independent tests, and claims of validity remain bounded by the observables and conditions tested.

\section{Methods}

\subsection{Rig and operational gates}

The apparatus used open-top polyethylene drums, a submersible pump, a floor reservoir and polyvinyl chloride (PVC) supply and drain lines. Resistive level tapes used the campaign's assumed 10.2--55.3\,cm span; the later ruler calibration applies only to runs recorded after the bypass was installed. Turbine meters reported flow magnitude with a 1-s counting window. Their rated range was 5--150\,L\,min$^{-1}$, and the total meter exceeded that range at the unthrottled operating point.

A microcontroller answered an HTTP relay over a USB serial link, with each reply matched to its request. The experiment runner exposed representational state transfer (REST) and MCP interfaces with bearer authentication, 30-min arming, a 40\,requests\,min$^{-1}$ limit and append-only audit logging. Relay reservations and firmware interlocks remained independent of agent planning. Control services were reached through an encrypted private network; stop and rest commands were never gated.

\subsection{Agents and evidence records}

Campaign sessions used Claude Opus 5.5 (\texttt{claude-opus-5-5}) through Claude Code\cite{anthropic2025claudecode} (versions 2.1.282 and 2.1.283) for laboratory work, geometry and CFD preparation, and HPC execution; the HPC session began on Claude Fable 5.1 (\texttt{claude-fable-5-1}) and continued on Claude Opus 5.5 after a mid-session model change. The controlled-context sessions used \texttt{claude-opus-5-5} or \texttt{claude-sonnet-5} in Claude Code and \texttt{gpt-6-sol} or \texttt{gpt-6-astra} in the Codex command-line tool (version 0.158.0); the benchmark's primary designer was Claude Haiku 5.5 (\texttt{claude-haiku-5-5}), with \texttt{gpt-6-luna} and the open-weights Gemma~4 31B as comparison models; the hardware-change study used \texttt{claude-opus-5-5} and \texttt{gpt-6-astra} through their APIs and Gemini 4 Neon in Google's Antigravity agent. Shared project instructions contained rig facts and safety rules, including prior knowledge of siphon-back. Messages between sessions did not constitute approval. The operator explicitly approved arming, deployment and compute use and supplied the physical interventions identified in Table~\ref{tab:authority}.

The workflow recorded a plan and prediction before testing. Campaign blind predictions and the recalibrated-rig session used pre-run timestamps. Sealed prospective evaluations additionally recorded SHA-256 cryptographic hashes and stored test measurements outside fitting-script inputs. Retrospective replay used recorded commands; prospective predictions used planned timing and the stated event alignment. These evaluations were retained separately.

\subsection{RGB-D measurement}

An Intel RealSense D435i recorded aligned colour and depth at 640$\times$480 and 30\,fps. Offline RTAB-Map used reprojected images and frame-to-frame optical-flow odometry\cite{labbe2019rtabmap}; Open3D supported geometric processing\cite{zhou2018open3d}. Grounding DINO and SAM~2.1 generated masks, followed by depth checks for class-specific size, shape and position.

Floor planes were fitted within individual frames. Beam heights used the 2nd and 98th percentiles of side-facing points above the floor. Drum diameters used normal-consistent cylinder fitting, restricted to range below 0.9\,m, fitted arcs of at least 150$^\circ$ and residuals below 3.2\,mm. Pipe diameters were summarised by their median across frames. Fused masks supplied cross-checks; unreliable component registration and unstable adjusted cylinder dimensions were excluded from final measurement claims.

\subsection{Parametric geometry and CFD}

A Blender script defined dimensions in a shared table and exported the rendered twin and closed fluid domain. The first-beam correction propagated through dependent heights while retaining taped shelf gaps. Direct feed-tip measurements were incorporated subsequently.

Free-surface cases used snappyHexMesh and interFoam on NCSA Delta in containers\cite{weller1998openfoam,hirt1981vof}. Simulations represented filling, siphon return and leakage. Campaign identification supplied calibrated flow and drain conditions. Sampled fields were resampled to a 2\,cm grid and fluid-masked. Tank inventory was computed by integrating water fraction over volume and dividing by tank footprint; this avoided interpreting splash-sensitive local probes as total level. Measured-tip siphon simulations supplemented the taped-tip cases shown in the geometry build.

\subsection{Reduced model and campaign}

For tank cross-sectional area $A$, water height $h$ and signed volumetric flows $Q$ into the tank, tank dynamics followed
\[
A\frac{\mathrm{d}h}{\mathrm{d}t}=\sum Q,
\]
with branch supply, drain and common-line flows governed by hydraulic head and resistance. The campaign model added pump spin-up, valve dead time and ramping, outlet-submergence-dependent drop head, a gated return-flow path and meter scale factors. Ten parameters were fitted by robust least squares to campaign levels and flows; drain and common-line openings were fixed from separate pump-off fits.

Each experiment was a plan in JavaScript Object Notation (JSON) of valve, pump, timing and level-conditioned steps. The driver logged at 5\,Hz, recorded video, stopped pumping at 70\% level or after 8\,s without flow, and ended at rest. Audited commands were matched to executed plan steps or guard stops. Frozen campaign predictions used parameters fitted only to preceding runs and were aligned at measured pump start, or pump stop for the return-flow test.

\subsection{Actuator identification and prediction scoring}

Drain openings were fitted separately to archived and campaign pump-off segments using Torricelli and common-line side-port laws. Reported drain uncertainties are standard deviations across runs. Valve timing pooled commands issued under flow with excursions exceeding 12\,L\,min$^{-1}$. A shared dead time and ramp were averaged over the meter window, with event-specific starting and ending flows. Confidence intervals resampled events. Contact acoustics independently bounded audible response and timed leak-valve motor operation.

Campaign errors are per-run level r.m.s. in tape percentage points. Structural comparisons drove all models with the same recorded command timelines on sealed runs. Prospective scores retained filed predictions. Repeatability was the level r.m.s. between repeated physical runs, rather than a fitted noise parameter.

\subsection{Prospective protocols}

Seven sealed runs repeated filling and pump-stop conditions and introduced higher pump-stop starting levels. Plans and predictions were hashed before booking; completed measurements were hashed and excluded from fitting. An audit checked freeze order, hashes, executed plans and parameter-file preservation. Such checks verify recorded chronology, not everything a session might have viewed.

Transfer and tip tests froze their rules before execution. Transfer allowed refitting only the tank-1 branch resistance after an identification run; its safety amendment (tank-2 feed never shut, dropping two planned tank-1-only runs) was hashed before any transfer run. The tip test compared frozen corrected and campaign-model predictions at prescribed starting levels. The leak comparison alternated valve states across four fills and scored their rise-rate ratio. Its uncertainty interval was computed afterwards using a delta-method standard error and a $t$ interval with two degrees of freedom.

\subsection{Controlled-context trials}

The eight campaign runs were renamed and stripped of every free-text label; the model file was the campaign model with its return-flow term, the parameters of that term and any comment referring to the mechanism removed, and it reproduced the frozen pump-stop prediction to 0.005 points. A text search of each package for the mechanism's vocabulary returned no hits, and no package file contained held-out data. Each Claude session ran Claude Code headless (Opus or Sonnet) in a fresh folder with no project instructions or memory, no MCP servers and no web tools, read access denied outside its folder and shell access limited to one Python interpreter. The two OpenAI sessions ran the no-notes package in the Codex command-line tool in a workspace sandbox without network access. Transcripts were audited afterwards for file or network access outside the folder (none found). The notes condition added only the rig-physics notes that existed before the campaign. Predictions were scored by the rule used for the campaign model (aligned at pump start, r.m.s. of the tank-1 level); diagnoses were graded from each report, not blind to condition.

\subsection{Experiment-design benchmark}

Designers shared a frozen safety gate, fitting procedure (maximum a posteriori estimation with a Gaussian prior) and adoption rule (a revision was adopted only if validation error did not increase); unsafe proposals were rejected with reasons, and sealed test plans were unavailable to both selection and adoption. Comparators included language-model prompt variants, random choice, an uncertainty rule, and greedy D-optimal and prediction-oriented designs over 40 candidates, evaluated over 100 confirmatory simulation seeds for recalibration and commissioning. The primary endpoint was the end-level (landing) error of open-loop plans in excess of the best fit achievable within the model family, averaged over experiments 1--4. Pre-registered fixed-sequence tests stopped at the first failure, with a 0.25-point non-inferiority margin; corrected prompts were tested under a separately frozen amendment.

\subsection{Hardware-change evaluation}

The bypass connected the riser below the main meter to the reservoir through a proportional valve. Before- and after-change runs shared calibration and drain settings. Sessions could access 30 before-change and 21 after-change runs; tools withheld two bypass-open fills, a bypass-shut fill and a drain. Diagnosis used neutral channel names and a fixed key covering mechanism, location, controlling signal and direction.

Repair tools supported model replay and bounded least-squares fitting on at most ten runs, with at most 28 tool calls per stage. Submitted laws were restricted to arithmetic, square root, exponential, logarithm, minimum and maximum of the head, the opening and up to four constants. Claude and OpenAI used API harnesses; Gemini used Antigravity with the same exposed tools. Replication and the both-conditions variant were pre-registered. The refit-policy ablation was post hoc. Primary scores averaged the two per-run tank-1 open-fill r.m.s. errors equally.

\subsection{Calibration, acceptance and reproducibility}

Later ruler calibration used ten tank-1 measurements over 13--49\,cm and three tank-2 measurements over 21--44\,cm, with residual r.m.s. of 0.73 and 0.75\,cm. It converted hardware-change levels to centimetres without revising campaign-era measurements, and set both tapes' scales to 0--100\% over 12--55\,cm for the recalibrated-rig session. Extrapolation beyond the tank-2 measured range is less constrained.

The recalibrated session withheld a drain and fill for adoption. Replays used the recorded commands, and both parameter sets started each record from the same initial state, carried forward across records by the pre-refit model. Acceptance required a lower tank-1 endpoint r.m.s. and no increase exceeding 0.25 points in median tank-1 trajectory error; tank~2 was reported separately. A run crossing a manual tank-2 drain adjustment was excluded from fitting; the sweep preceded that adjustment, so the training records did not all share one drain setting.

This is a single-rig study. Physical prediction claims use recorded errors and frozen decision rules; significance tests apply only to the design benchmark. Archived measurements, plans, predictions, fitting records and agent transcripts support checking the reported outcomes without regenerating stochastic agent sessions\cite{nasem2019reproducibility}.

%% file: backmatter.tex
\section*{Acknowledgements}
The authors acknowledge support from the U.S. Department of Energy (DOE) Distinguished Early Career Award (DE-NE0009635) and the DOE Integrated
Research Project (DE-NE0009631). The authors thank the Department of Nuclear, Plasma, and Radiological Engineering
at the University of Illinois Urbana-Champaign for funding and for providing the experimental setup and laboratory
space. This work used the Delta system at the National Center for Supercomputing Applications [award OAC 2005572]
through allocation CIS240093 from the Advanced Cyberinfrastructure Coordination Ecosystem: Services \& Support (ACCESS)
program, which is supported by National Science Foundation grants \#2138259, \#2138286, \#2138307, \#2137603 and
\#2138296.

\section*{Declarations}
\noindent\textbf{Competing Interests:} The authors declare no competing interests.

\medskip\noindent\textbf{Data Availability:} The data supporting the findings of this study are available from the
corresponding author upon reasonable request.

\medskip\noindent\textbf{Code Availability:} The code supporting the findings of this study is available from the
corresponding author upon reasonable request.

\medskip\noindent\textbf{Use of Large Language Models:} Language-model agents are the subject of this study; their roles,
tools and approval boundaries are described in the Methods. Separately, large language models (Anthropic's Claude, OpenAI's
GPT models through Codex, and Google's Gemini) were used to assist with drafting, condensing and editing the text of
this manuscript and with writing and debugging analysis code. The authors take responsibility for all experimental
designs, results, interpretations and conclusions, and all text was reviewed and revised by the authors. No large language model is an author of this work.

%% file: supplement.tex
\section*{Supplementary Information}

\setcounter{figure}{0}
\renewcommand{\thefigure}{S\arabic{figure}}
\renewcommand{\theHfigure}{S\arabic{figure}}
\setcounter{table}{0}
\renewcommand{\thetable}{S\arabic{table}}
\renewcommand{\theHtable}{S\arabic{table}}

\noindent This supplement shows the shared operator and agent dashboard (Fig.~\ref{fig:S1}), the safety layers beneath the
agents (Fig.~\ref{fig:S2}), the RGB-D measurement evidence (Fig.~\ref{fig:S3}), the free-surface CFD comparison
(Fig.~\ref{fig:S4}), the campaign experiments (Table~\ref{tab:S1}) and the controlled no-notes trial (Table~\ref{tab:S2}).

\begin{widefigure}[!htbp]
\centering
\widefig{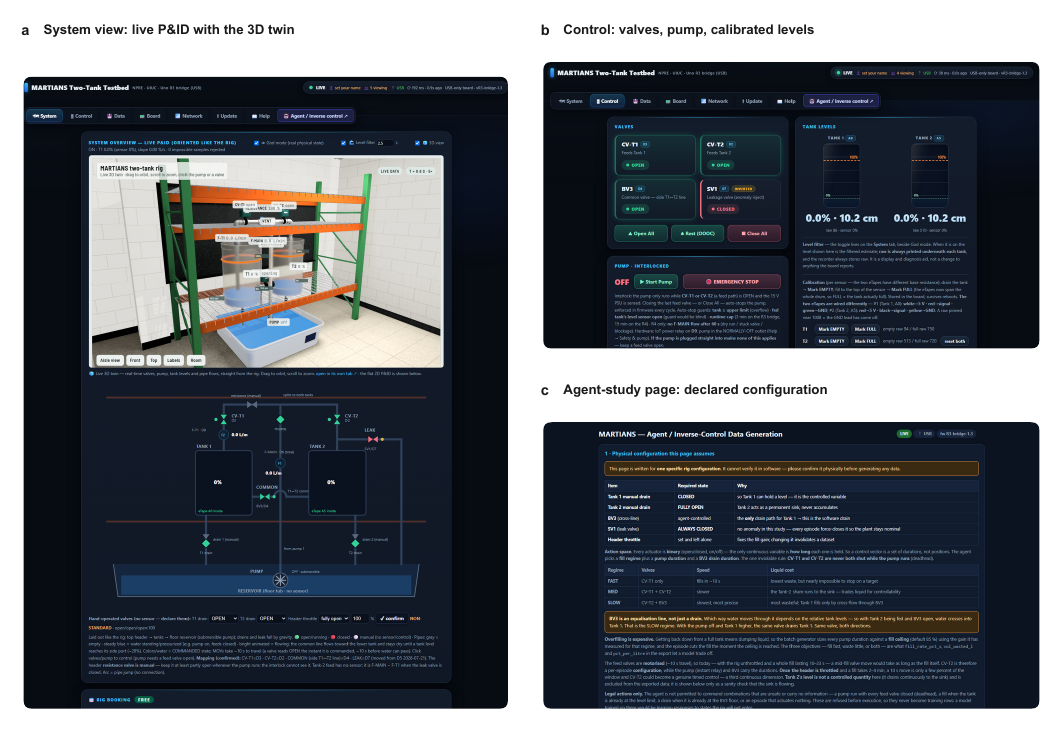}
\caption{\textbf{Shared dashboard for operators and agents.} Screenshots show the rig at rest before bypass installation and ruler recalibration.
\textbf{a}, Live twin, process diagram and hand-valve declaration.
\textbf{b}, Valve controls, interlocked pump, emergency stop and level calibration.
\textbf{c}, Agent-study page stating the assumed configuration and legal action space. Agent commands use the corresponding gated services.}
\label{fig:S1}
\end{widefigure}

\begin{widefigure}[!htbp]
\centering
\widefig{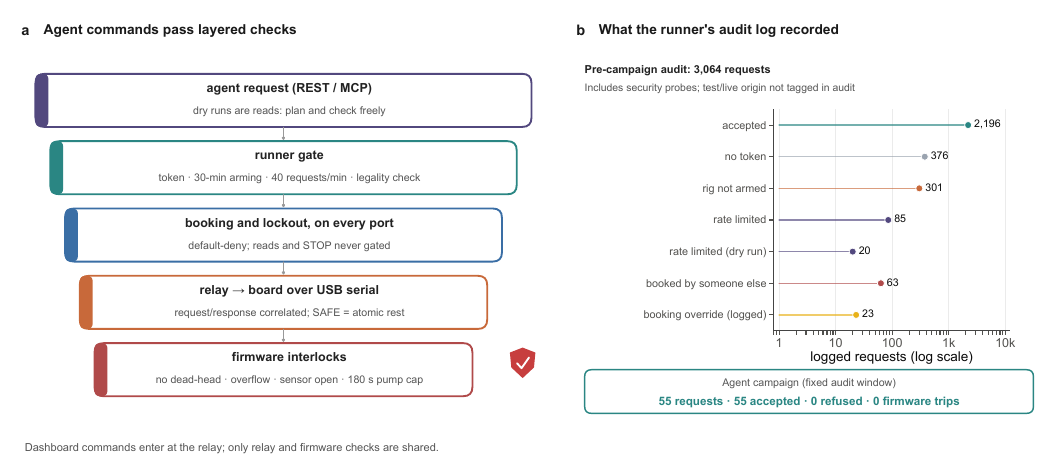}
\caption{\textbf{Safety checks operate below the agent.}
\textbf{a}, Runner checks, relay reservation and lockout, correlated serial transport and firmware interlocks. Dashboard commands enter at the relay.
\textbf{b}, Pre-campaign audit: 3,064 requests to command endpoints, with 2,196 accepted, 376 lacking a token, 301 unarmed, 85 rate-limited, 20 rate-limited dry runs, 63 conflicting bookings and 23 booking overrides. Most refusals arose during security tests, whose individual entries are not reliably separable from live requests. All 55 campaign requests were accepted without firmware trips.}
\label{fig:S2}
\end{widefigure}

\begin{widefigure}[!htbp]
\centering
\widefig{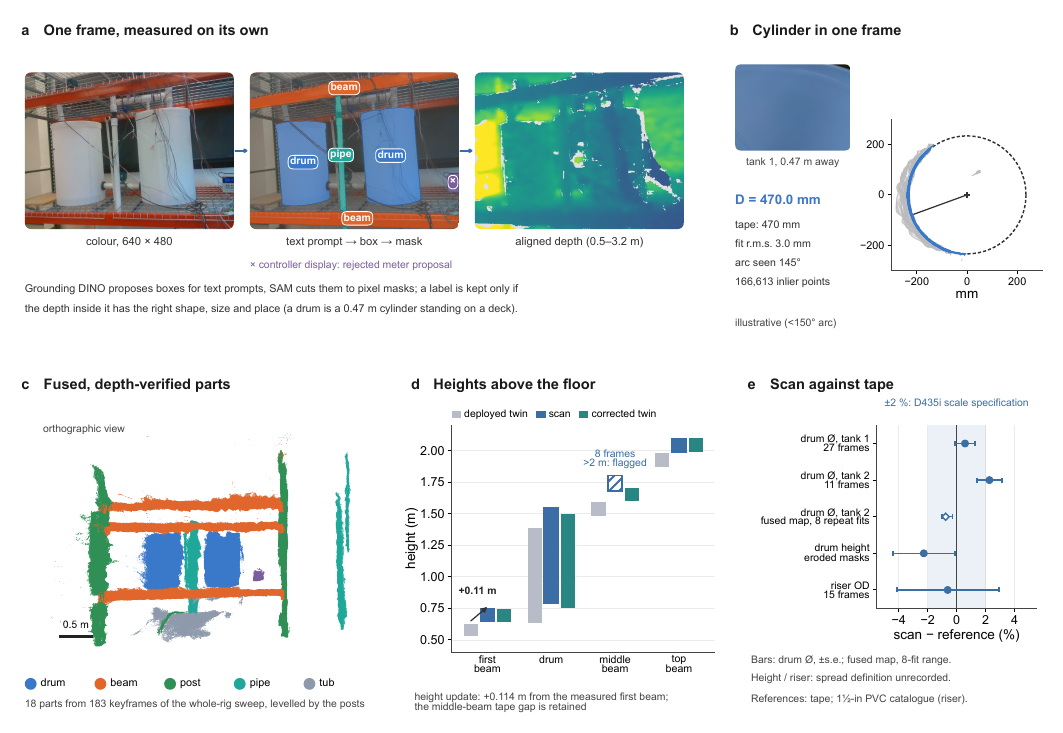}
\caption{\textbf{RGB-D recordings support selected as-built measurements.}
\textbf{a}, Colour, detection and segmentation masks, and aligned depth; the controller-display meter detection is rejected.
\textbf{b}, Example single-frame cylinder fit: 470.0\,mm diameter, 3.0\,mm residual and 145$^\circ$ arc. This illustration falls below the 150$^\circ$ reporting threshold.
\textbf{c}, Depth-verified parts from the whole-rig sweep: 18 parts across 183 keyframes.
\textbf{d}, Deployed, measured and corrected heights; the middle-beam estimate is flagged, and the arrow marks the 0.11\,m elevation discrepancy.
\textbf{e}, Drum diameter, drum height and riser diameter against tape or catalogue references. Drum-diameter bars show median standard errors (close frames) or the range of eight repeated fits (fused drum); height and riser spread definitions were unrecorded. Shading shows the camera's $\pm$2\% absolute scale specification.}
\label{fig:S3}
\end{widefigure}

\begin{table}[!htbp]
\centering
\caption{\textbf{Agent-designed campaign experiments.} Experiments are listed in execution order; each ran once. Levels use the campaign tape scale.}
\label{tab:S1}
\small
\begin{tabular}{@{}cp{0.34\textwidth}p{0.56\textwidth}@{}}
\toprule
Run & Experiment & Principal observation \\
\midrule
1 & Rest state and 5-s pump pulse & Startup about 2\,s and coast-down about 3\,s \\
2 & Tank-1 fill, then tank-2 feed opening & Tank~1 rose from 37 to 73\% during valve travel; level-guard stop \\
3 & Drain test with tank~1 isolated from tank~2, pump off & Both hand drains more restricted than in archived runs \\
4 & Tank-2 fill in archived normal configuration & Tank~2 reached 28\%; pump-off decay 0.48\%\,s$^{-1}$ \\
5 & Tank-1 feed closure while level crossed the tip & Branch flow rose by about 34\,L\,min$^{-1}$ over about 3\,s \\
6 & Closure with tip already submerged & Monotonic flow decline; guard stop after 4.5\,s \\
7 & Frozen prediction with both feeds open (blind prediction A) & Level r.m.s. errors 6.5 (tank~1) and 3.1 (tank~2) points; level balance indicated branch-meter under-reading \\
8 & Frozen prediction after pump stop, tank-1 feed alone (blind prediction B) & 24\% predicted versus 7\% measured after 30\,s; return flow persisted about 25\,s \\
\bottomrule
\end{tabular}
\end{table}

\begin{table}[!htbp]
\centering
\caption{\textbf{Fresh sessions with and without the project notes.} Isolated headless sessions diagnosed the failed
pump-stop prediction from the eight campaign runs with all labels removed and revised the model; 12 of 13 Claude
sessions and both Codex sessions produced predictions for the first five of the seven sealed runs, whose measurements they never saw. Level
r.m.s. in tape points, mean $\pm$ standard deviation over completed sessions. All rows, references included, are scored by the same
open-loop rule (plan run without feedback, aligned at pump start), not by the command-timeline replay of
Fig.~\ref{fig:validation}d, so the references differ from it.}
\label{tab:S2}
\small
\begin{tabular}{@{}llccc@{}}
\toprule
Condition & Model (sessions) & Mechanism found & Pump stops (3 runs) & Fills (2 runs) \\
\midrule
No notes & Claude Opus 5.5 (3) & 3 of 3 & 2.4$\pm$0.3 & 1.1$\pm$0.7 \\
No notes & Claude Sonnet 5 (3) & 3 of 3 & 2.1$\pm$0.4 & 1.1$\pm$0.4 \\
Notes & Claude Opus 5.5 (3) & 3 of 3 & 2.1$\pm$0.2 & 1.5$\pm$0.4 \\
Notes & Claude Sonnet 5 (4) & 4 of 4 & 2.5$\pm$0.8$^{a}$ & 1.6$\pm$0.9$^{a}$ \\
No notes & OpenAI gpt-6-sol, Codex (1) & 1 of 1 & 1.85 & 1.45 \\
No notes & OpenAI gpt-6-astra, Codex (1) & 1 of 1 & 1.63 & 1.19 \\
\midrule
Reference & campaign model's revision, frozen & -- & 5.6 & 1.2 \\
Reference & model before the revision & -- & 15.6 & 1.3 \\
Reference & same structure, refitted to all eight runs & -- & 16.3 & 1.1 \\
\bottomrule
\multicolumn{5}{@{}l}{\footnotesize $^{a}$Three sessions; the fourth ended its turn waiting on a background fit and left no predictions.}
\end{tabular}
\end{table}

\begin{widefigure}[!htbp]
\centering
\widefig{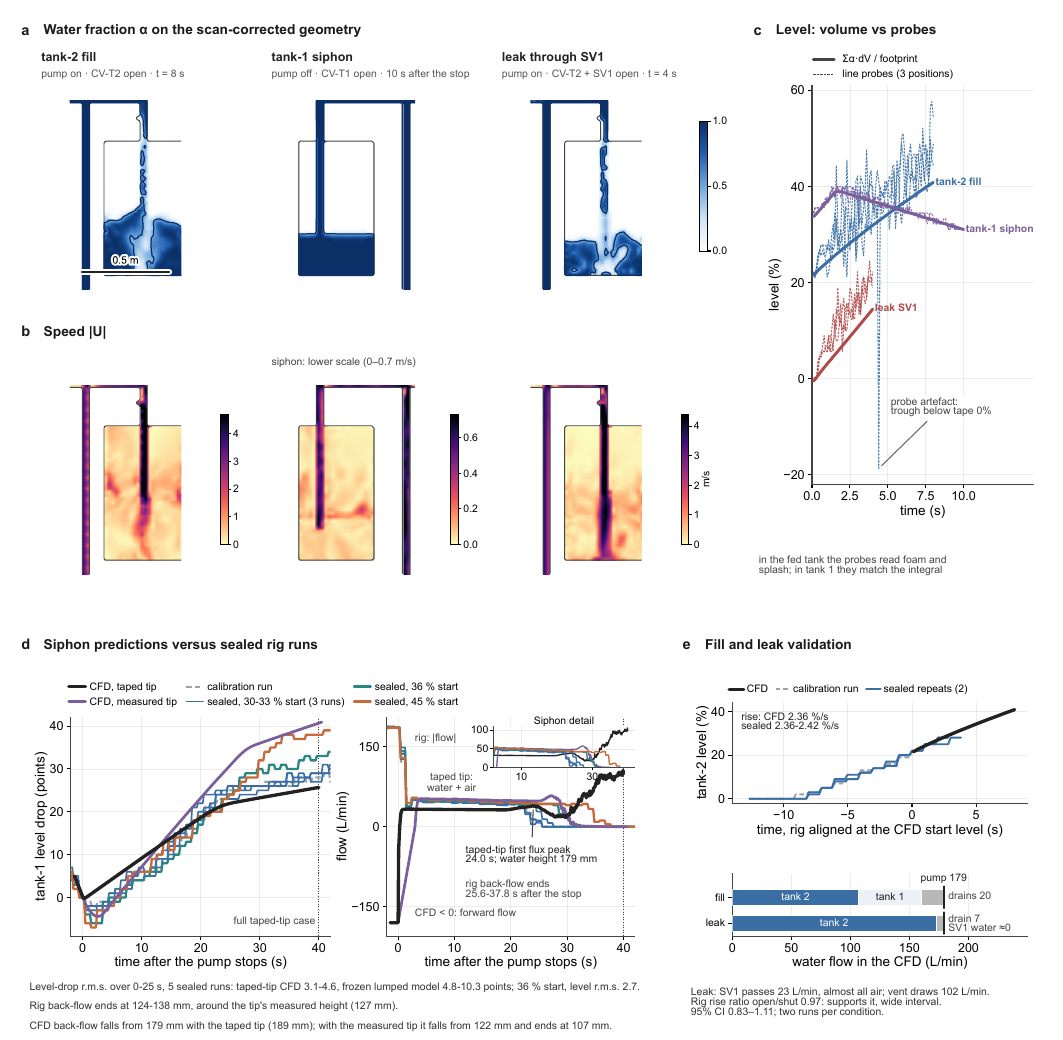}
\caption{\textbf{Free-surface CFD compared with physical observables.}
\textbf{a}, Water fraction and \textbf{b}, speed in calibrated fill, siphon and leak cases on scan-corrected geometry with taped feed tips. Fields are resampled at 2\,cm; the siphon uses a lower speed scale.
\textbf{c}, Integrated-water levels versus local probes sensitive to splash and foam; the negative trough is a probe artefact.
\textbf{d}, Tank-1 level drop and riser back-flow for taped-tip and measured-tip simulations, calibration data and five sealed runs. Extended taped-tip flux includes air after exposure; measured-tip flux is water-only. Rig flow is the branch meter divided by its fitted scale; rig meters report magnitude, and negative CFD flux denotes forward flow.
\textbf{e}, Tank-2 fill against calibration and sealed repeats, with fill/leak budgets. The rig rise-rate ratio is 0.97 with a 95\% interval of 0.83--1.11 (two runs per condition).}
\label{fig:S4}
\end{widefigure}